\documentclass[10pt,twocolumn,letterpaper]{article}

\usepackage[pagenumbers]{cvpr}

\usepackage{cuted} 

\usepackage{currfile} 

\usepackage{caption} 

\usepackage{microtype}

\definecolor{linkblue}{rgb}{0.21,0.49,0.74}
\usepackage[breaklinks,colorlinks,allcolors=linkblue]{hyperref}

\def\confName{Preprint}
\def\confYear{2026}

\usepackage{textcomp}
\usepackage{float}
\usepackage{placeins}
\usepackage{multirow}
\usepackage{cuted}

\begin{document}

\title{%

  SpikeRWKV: Efficient Spatiotemporal Representation Learning with Receptance Weighted Key-Value Modeling for Spiking Vision
}

\author{%
  Yusen Qiu$^{1}$, Long Chen$^{2}$, Jiangrong Shen$^{3}$, Hongming Xu$^{1}$, Shuo Yu$^{1}$, Qi Xu$^{1}$, Hongwei Ge$^{1}$\\[2pt]
  $^{1}$Dalian University of Technology \quad
  $^{2}$Imperial College London \quad
  $^{3}$Xi'an Jiaotong University
}

\maketitle

\begin{abstract}

  Spiking neural networks (SNNs) offer an energy-efficient backbone for
  event-based vision, where accurate recognition requires both spatial modeling
  of scene structure and temporal modeling of how events unfold. Spiking
  Transformers capture global spatial dependencies through self-attention, yet
  the dense pairwise query-key interactions of self-attention scale quadratically
  with the number of spatial tokens, ignore spike sparsity, and leave temporal
  information to the implicit dynamics of spiking neurons. This calls for a
  spike-compatible framework that couples efficient global spatial aggregation
  with explicit temporal modeling. To this end, we propose SpikeRWKV, which
  performs joint spatiotemporal modeling through weighted key-value (WKV)
  recurrence over binary spikes. Spatially, bidirectional WKV scans along two
  orthogonal axes aggregate global context with linear complexity. Along time, the
  Temporal WKV SCAN with learnable decay carries historical spike activity across
  timesteps in a recurrent state. Selective Spike Gating then introduces channel
  competition within each head, so that the aggregated responses are selectively
  transmitted as binary spikes. Experiments show that SpikeRWKV achieves the best
  accuracy on CIFAR10-DVS and N-Caltech101, matches or exceeds the strongest
  baselines on CIFAR-10, CIFAR-100, DVS-Gesture and N-CARS, and reaches the best
  ImageNet-1K accuracy at its $\sim$16.6M-parameter budget.
\end{abstract}

\section{Introduction}
Spiking neural networks (SNNs) encode signals as discrete spike events, offering
energy-efficient computation for low-power, real-time event-based
vision~\cite{maass1997,gallego2020}. Event streams carry both spatial structure
within each frame and dynamics across frames, so accurate recognition requires
both spatial modeling to capture scene structure and temporal modeling to capture how
events unfold. Spiking Transformers extend SNNs with self-attention to capture
global spatial dependencies~\cite{zhou2023spikformer}. However, self-attention
that computes query-key interactions between every pair of spatial tokens has
quadratic computational complexity, making high-resolution inputs expensive to
process. Moreover, dense attention does not inherently exploit the sparsity of
spike activity, while temporal information is left largely to the implicit
dynamics of spiking neurons. These limitations motivate a spike-compatible
framework that couples efficient global spatial aggregation with explicit
temporal modeling.

Existing approaches address spatial efficiency or temporal integration, but combining both within a spike-compatible architecture remains challenging. Spiking self-attention (SSA) retains explicit
pairwise query-key interactions, resulting in quadratic complexity in the
spatial token count~\cite{zhou2023spikformer}. QKFormer uses linear-complexity binary gating rather than explicit cross-token aggregation, but retains quadratic SSA in its final stage~\cite{zhou2024qkformer}. TEFormer combines channel-gated spatial attention with causal temporal attention, but likewise retains pairwise spatial attention in its deepest stage and the associated quadratic cost~\cite{teformer2026}.
Receptance Weighted Key Value (RWKV) offers a linear-cost alternative to pairwise attention through recurrent weighted aggregation. However, its original formulation processes one-dimensional sequences of continuous-valued features and is not designed to preserve two-dimensional image structure or support binary spike communication~\cite{peng2023rwkv}. Vision-RWKV incorporates image structure through bidirectional spatial aggregation and local token shifting, but is
designed for continuous single-image features and does not explicitly integrate information across the timesteps of an event sequence~\cite{duan2025visionrwkv}. Its continuous-valued receptance gate also requires adaptation to produce binary spike outputs. Adapting RWKV-style aggregation to spiking vision therefore calls for a framework
that combines linear-cost global spatial modeling, explicit temporal integration, and spike-compatible gating for selective transmission of aggregated responses.

\begin{figure}[!t]
  \centering
  \includegraphics[width=0.90\columnwidth]{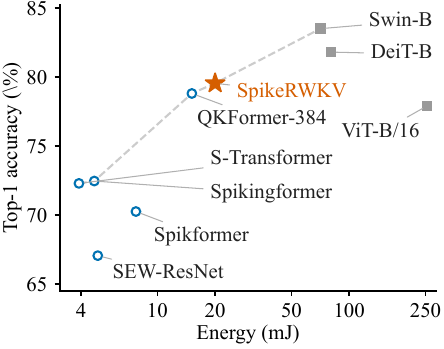}
  \caption{Top-1 accuracy against inference energy on ImageNet-1K, with energy on
  a log scale. Circles mark directly trained spiking models, squares mark
  full-precision ANN transformers, the star marks SpikeRWKV, and the dashed line
  traces the Pareto frontier of the plotted models. SpikeRWKV lies on this
  frontier: it surpasses ViT-B/16 in accuracy at about one-twelfth of its energy
  (20.0 vs 254.84~mJ). Baseline energies follow their own accounting
  conventions, so the comparison is indicative rather than exact.}
  \label{fig:imagenet_pareto}
\end{figure}

We propose SpikeRWKV, a spiking framework that replaces dense pairwise attention
with a spike-compatible weighted key-value (WKV) recurrence for joint
spatiotemporal modeling of event streams. Spatially, two-axis bidirectional WKV (Bi-WKV) incorporates two-dimensional spatial structure through horizontal and vertical scan orders, aggregating global context with linear complexity in the spatial token count. Deeper variants use one axis per stage, whereas shallow variants average the outputs of both axes within each stage. Temporally, a temporal WKV scan maintains a recurrent state with learnable decay to integrate spike activity across timesteps. Selective Spike Gating, serving as the spiking counterpart of RWKV receptance, controls the transmission of aggregated responses as binary spikes. Together, these components unify efficient global spatial aggregation, explicit temporal integration, and binary spike communication. Our contributions are as
follows:
\begin{itemize}
  \item \textbf{Spike-compatible linear framework for spatiotemporal modeling.}
        We introduce SpikeRWKV, which combines a novel Temporal WKV SCAN with learnable decay for explicit temporal integration and a novel bidirectional spatial WKV aggregation mechanism (Bi-WKV) for long-range spatial dependency modeling, enabling spike-compatible spatiotemporal processing with linear token complexity.

  \item \textbf{Spike-compatible gating.} We introduce Selective Spike Gating,
        which combines log-mean-exp channel pooling with spiking activation to
        selectively transmit aggregated responses through binary,
        input-dependent control, preserving compatibility with spiking
        computation.

  \item \textbf{Validation on static and neuromorphic benchmarks.} SpikeRWKV
        reaches the best accuracy on CIFAR10-DVS and N-Caltech101, matches or
        exceeds the strongest baselines on CIFAR-10, CIFAR-100, DVS-Gesture and
        N-CARS, and reaches the best ImageNet-1K accuracy at its
        $\sim$16.6M-parameter budget while staying on the accuracy--energy Pareto
        frontier (Figure~\ref{fig:imagenet_pareto}).
\end{itemize}

\section{Related Work}
\label{sec:related}
Spiking neural networks are commonly trained through surrogate-gradient learning or ANN-to-SNN conversion. Direct training uses surrogate derivatives to backpropagate through the non-differentiable spike function~\cite{neftci2019surrogate,wu2018stbp}. ANN-to-SNN conversion maps the activations of a trained ANN to spiking responses through weight normalization and activation or threshold calibration~\cite{diehl2015fast,rmp2020,qcfs2022}.

\subsection{Spiking Spatiotemporal Modeling}
Modeling event streams requires both spatial interactions within each timestep and temporal integration across timesteps. SNNs rely primarily on membrane-potential accumulation for implicit temporal modeling~\cite{maass1997}, but capturing long-range dependencies in event streams may require more explicit temporal integration~\cite{gallego2020}. Spiking Transformers introduce self-attention to capture global spatial dependencies~\cite{zhou2023spikformer}. Building on spatial attention, TEFormer introduces a learnable lower-triangular causal kernel to explicitly model temporal dependencies, but retains pairwise spatial attention in its deepest stage, leaving a quadratic bottleneck in the spatial token count~\cite{teformer2026}.

This bottleneck motivates alternatives to pairwise attention, including factorized attention~\cite{katharopoulos2020linear} and recurrent sequence models such as selective state-space models~\cite{gu2024mamba} and RWKV~\cite{peng2023rwkv}. RWKV uses decaying recurrent states for linear-complexity sequence modeling, providing a basis for temporal memory. Vision-RWKV adapts WKV aggregation to images through bidirectional spatial scanning (Bi-WKV) and local token shifting (Q-shift), but does not explicitly integrate information across event timesteps~\cite{duan2025visionrwkv}. To address this limitation, SpikeRWKV adds a Temporal WKV SCAN for explicit temporal integration and a selective receptance gate for binary spike transmission.

\subsection{Selective Gating in Spiking Networks}
Biological neural circuits regulate responses through interactions among neurons. Divisive normalization scales neuronal responses relative to pooled population activity~\cite{heeger1992normalization,carandini2012normalization}, while winner-take-all circuits provide a mechanism for selective activation~\cite{maass2000wta}. These principles motivate adaptive feature selection in neural networks. For example, SE blocks recalibrate channel responses through inter-channel dependencies~\cite{hu2018senet}. More broadly, gates regulate information flow in architectures from LSTMs~\cite{hochreiter1997lstm} to gated attention~\cite{qiu2025gated}.

In SNNs, QKFormer derives binary token or channel gates from query spikes to mask key features~\cite{zhou2024qkformer}, and TEFormer uses channel-gated spatial attention alongside causal temporal modeling~\cite{teformer2026}. These designs highlight the role of input-dependent gating in selectively regulating spiking responses. For RWKV-style spiking aggregation~\cite{peng2023rwkv,duan2025visionrwkv}, gating must selectively transmit aggregated information while supporting binary spike communication. SpikeRWKV therefore introduces Selective Spike Gating as the spiking counterpart of RWKV receptance. The gate combines log-mean-exp pooling over the channels of a head with spiking activation to control the transmission of WKV-aggregated responses as binary spikes.


\section{Method}
\label{sec:bottleneck}

\subsection{Overview of SpikeRWKV}
\label{sec:arch}

\begin{figure*}[!t]
  \centering
  \includegraphics[width=\textwidth]{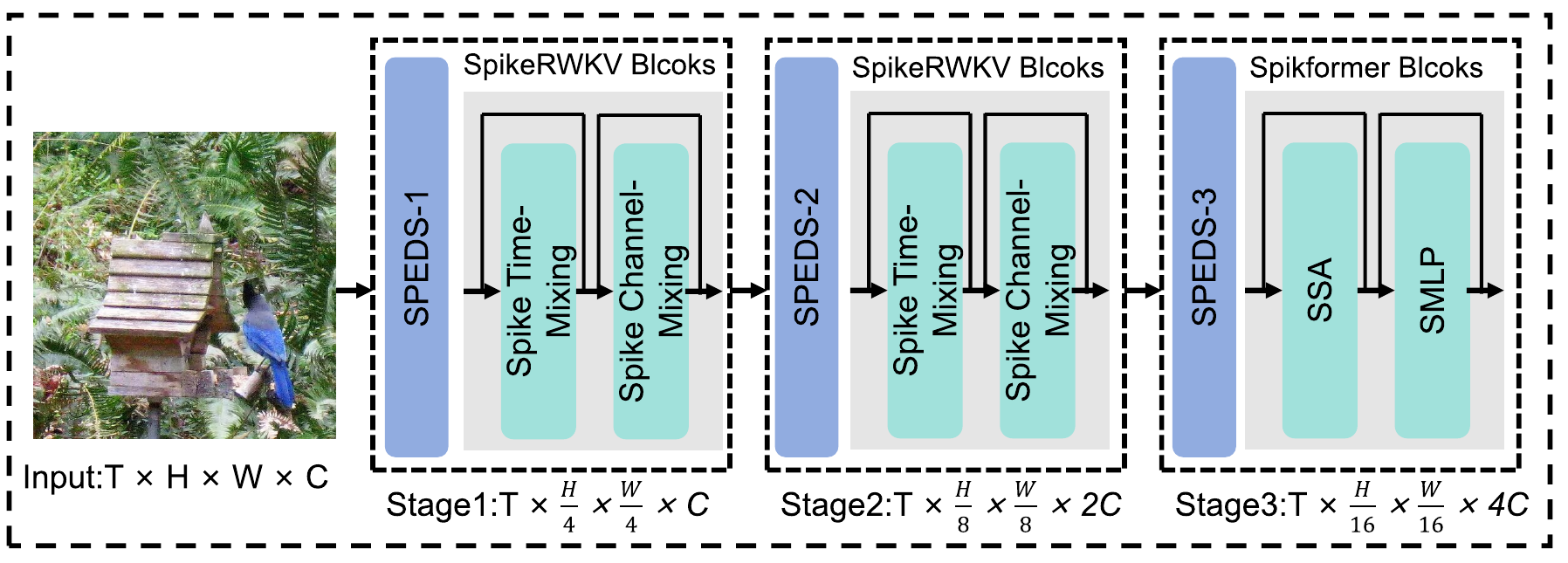}
  \caption{Overview of SpikeRWKV. Three hierarchical stages progressively reduce spatial resolution and increase channel width through spiking patch embedding and downsampling (SPEDS). In the static models the first two stages use SpikeRWKV blocks for spatial--temporal aggregation and the final stage combines spiking self-attention and a spiking MLP; the event models are two-stage, with a single SpikeRWKV stage followed by spiking self-attention.}
  \label{fig:overview}
\end{figure*}

We build on the QKFormer backbone~\cite{zhou2024qkformer} (Figure~\ref{fig:overview}), which also underlies the TEFormer baseline~\cite{teformer2026}, so the stage count, the spiking patch embedding and downsampling (SPEDS) and the channel widths follow the baseline; our change is the block inside each stage. On the static benchmarks, including ImageNet-1K, the backbone has three stages: Stages~1 and~2 are SpikeRWKV blocks, and Stage~3 is spiking self-attention followed by a spiking MLP. On the event datasets the backbone is two-stage, as in QKFormer: Stage~1 is a SpikeRWKV block and Stage~2 keeps spiking self-attention.

\begin{figure*}[!t]
  \centering
  \includegraphics[width=\textwidth]{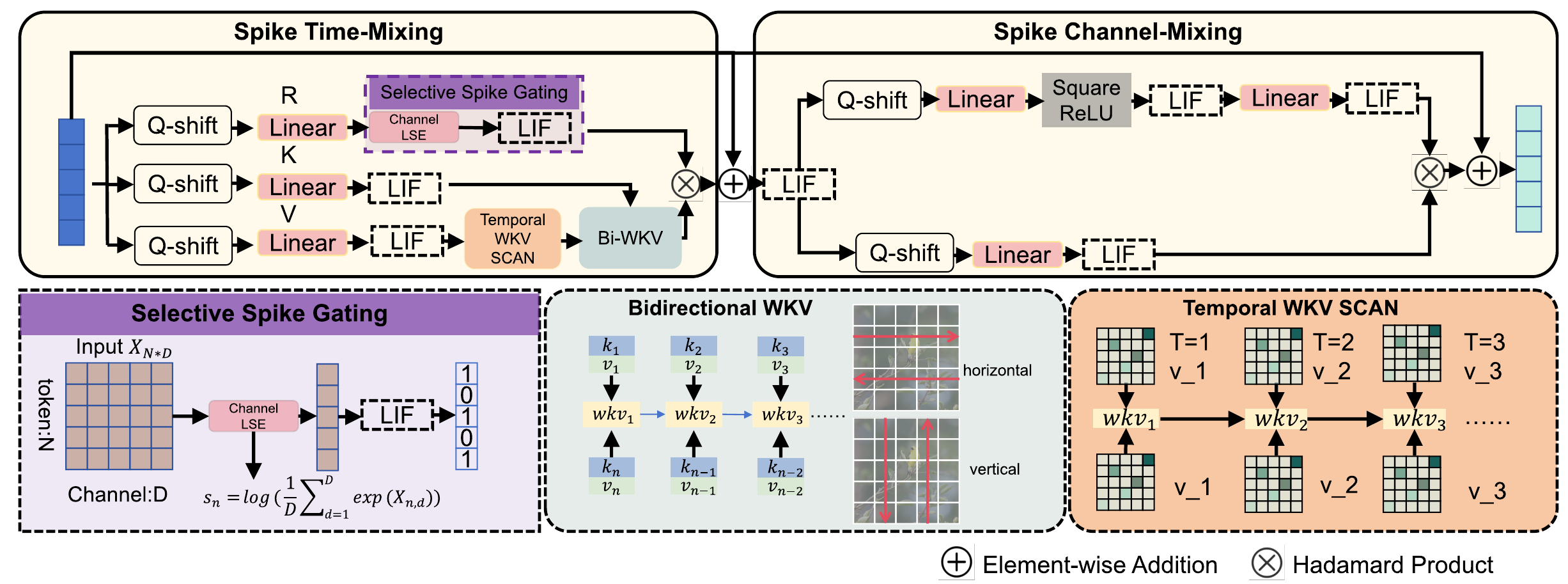}
  \caption{Architecture of the SpikeRWKV block. Spike Time-Mixing combines the Temporal WKV SCAN for temporal integration and Bi-WKV aggregation for long-range spatial dependency modeling. Selective Spike Gating provides spike-compatible, input-dependent gating of aggregated responses. Spike Channel-Mixing integrates information across channels to further refine feature representation. 
  }
  \label{fig:framework}
\end{figure*}

Each SpikeRWKV block contains two residual modules: Spike Time-Mixing for joint spatiotemporal modeling and Spike Channel-Mixing for channel feature refinement (\mbox{Figure~\ref{fig:framework}}). Within Spike Time-Mixing, Q-shift introduces local spatial context before features are projected into binary keys and values and continuous receptance responses. The Temporal WKV SCAN (Sec.~\ref{sec:temporal}) integrates current and historical value spikes using learnable decay, providing explicit temporal memory. Bi-WKV (Sec.~\ref{sec:prelim}) then uses the keys to aggregate the temporally enhanced values across spatial positions, capturing global spatial dependencies with linear complexity in the token count. Selective Spike Gating (Sec.~\ref{sec:gate}) determines which aggregated responses are transmitted. It combines Channel LSE pooling with a LIF neuron to generate an input-dependent binary gate for each head and spatial position. The selected features are projected and converted into the binary output. 
Spike Channel-Mixing (Sec.~\ref{sec:scm}) further refines token features through channel mixing and binary gating, enabling selective feature transmission with linear complexity in the token count.

\subsection{Spike Time-Mixing}
\label{sec:stm}

Spike Time-Mixing extends Vision-RWKV's spatial aggregation~\cite{duan2025visionrwkv} to spiking features by introducing explicit temporal integration and binary gating. Specifically, Q-shift enriches local spatial context before key and value spike generation. These spikes are processed by the Temporal WKV SCAN and Bi-WKV to capture temporal dependencies and global spatial context, followed by Selective Spike Gating to control the transmission of aggregated responses.

Bi-WKV processes a two-dimensional feature map in a one-dimensional scan order. Spatial neighbors can therefore become distant in the sequence, weakening their interaction under distance-dependent decay. To introduce local context before aggregation, Q-shift divides the channels into four groups and allows each group to receive features from a different neighboring position:
\begin{equation}
  \big[\text{Q-shift}(X)\big]_{c,h,w}
  =
  X_{c,\;h+\delta_h(c),\;w+\delta_w(c)},
  \label{eq:qshift}
\end{equation}
where \(X\in\mathbb{R}^{C\times H\times W}\) is the feature map at a given timestep, with the batch dimension omitted. The offset \((\delta_h(c),\delta_w(c))\) is assigned according to the channel group and takes one of four values: \((0,1)\), \((0,-1)\), \((1,0)\), or \((-1,0)\). Thus, each position receives features from its right, left, lower, and upper neighbors across different channel groups.

The original and shifted features are mixed separately for the key, value, and receptance branches:
\begin{equation}
  \begin{split}
    \hat{X}_k &= \mu_k \odot X
      + (1-\mu_k)\odot \text{Q-shift}(X), \\
    \hat{X}_v &= \mu_v \odot X
      + (1-\mu_v)\odot \text{Q-shift}(X), \\
    \hat{X}_r &= \mu_r \odot X
      + (1-\mu_r)\odot \text{Q-shift}(X), \\
    K_s &= \mathrm{SN}\big(\mathrm{BN}(W_K^{(t)}\hat{X}_k)\big), \\
    V_s &= \mathrm{SN}\big(\mathrm{BN}(W_V^{(t)}\hat{X}_v)\big),
  \end{split}
  \label{eq:tm-kv}
\end{equation}
where \(\mu_k,\mu_v,\mu_r\in\mathbb{R}^{C}\) are learnable channel-wise mixing coefficients, broadcast across spatial positions. The key and value branches apply linear projections, batch normalization, and LIF neurons to generate binary keys \(K_s\) and values \(V_s\). The locally mixed receptance input \(\hat{X}_r\) drives Selective Spike Gating. Here, \(\mathrm{SN}\) denotes a LIF neuron with binary output, and \(\mathrm{BN}\) denotes batch normalization~\cite{ioffe2015batchnorm}. The superscripts \((t)\) and \((c)\) distinguish time-mixing and channel-mixing projections. Both temporal and spatial recurrent aggregation require \(O(C)\) computation per token, excluding feature projections, where \(C\) is the channel width.

\subsubsection{Temporal WKV SCAN}
\label{sec:temporal}
Q-shift introduces local spatial context into the features that become the key and value spikes, but temporal information remains implicit in the dynamics of spiking neurons. We therefore introduce the Temporal WKV SCAN: a causal scan, run independently at each spatial position, that summarizes spike activity in a running state. The state stores one vector per position with one entry per channel, so a longer recording does not enlarge it.

The scan needs no separate key projection: the binary value spikes serve as both the content and the weights. At each timestep it discounts the previous state by a learnable per-channel decay \(w_t\), and it adds the current spike to the numerator as \(e^{V_{s,t}}\odot V_{s,t}\) and to the denominator as \(e^{V_{s,t}}\):
\begin{equation}
  \begin{split}
    & a_t = w_t \odot a_{t-1} + e^{V_{s,t}} \odot V_{s,t}, \\
    & b_t = w_t \odot b_{t-1} + e^{V_{s,t}}, \\
    & \mathrm{TempScan}(w_t, V_s)_t = a_t \oslash b_t,
  \end{split}
  \label{eq:temp-scan}
\end{equation}
where $a_t,b_t\in\mathbb{R}^{C_h}$ are the numerator and denominator states of one head with $C_h=C/n_h$ channels at a fixed spatial position, initialized as $a_0=b_0=\mathbf{0}$, so the ratio is defined for $t\ge1$. Here, $w_t$ is the per-channel temporal decay, parameterized as in Sec.~\ref{sec:prelim}, $V_{s,t}\in\{0,1\}$ is the value spike at timestep $t$, and $\odot$ and $\oslash$ denote element-wise multiplication and division. Since numerator and denominator carry the same decays and the same
$e^{V_{s,j}}$, the ratio $a_t\oslash b_t$ is a decay-adjusted, spike-weighted
activity ratio over the steps up to and including $t$, bounded in $[0,1]$.

This ratio already contains the current step, so the module also passes the
current spike through explicitly:
\begin{equation}
  \tilde{V}_s = V_s + \mathrm{TempScan}(w_t, V_s),
  \label{eq:tm-wkv}
\end{equation}
Because $V_s\in\{0,1\}$, the sum lies in $[0,2]$: the binary part keeps the
present spike visible in the output, while the graded part supplies the recent
history that a single binary value cannot carry by itself.

Only the previous state, the current spike and the decay are read, so the scan is causal and trains by backpropagation through time at a constant cost per step. The key spikes $K_s$ and the temporally enhanced values $\tilde V_s$ are then passed to the spatial Bi-WKV aggregation.

\subsubsection{Bi-WKV Aggregation}
\label{sec:prelim}
Following the Temporal WKV SCAN, we apply Bi-WKV aggregation based on Vision-RWKV~\cite{duan2025visionrwkv} to capture global spatial context. A learnable per-channel decay \(w\in(0,1)^{C_h}\) reduces the contribution of distant positions in scan order:
\begin{equation}
  \text{Bi-WKV}_{w}(K,V)_i
  =
  \frac{\sum_{j=1}^{N} w^{|i-j|}\odot e^{k_j}\odot v_j}
       {\sum_{j=1}^{N} w^{|i-j|}\odot e^{k_j}},
  \label{eq:biwkv}
\end{equation}
where \(k_j\) and \(v_j\) are the key and value at position \(j\), and \(|i-j|\) is the scan distance. All operations are channel-wise, and the denominator normalizes the weighted sum. Following RWKV~\cite{peng2023rwkv}, we parameterize the decay as \(w=\exp(-\exp(\theta))\), where \(\theta\) is learnable. The same parameterization is used for the spatial decays \(w_h,w_v\) and temporal decay \(w_t\). Forward and backward recurrences aggregate context from both directions without constructing a pairwise attention matrix. This requires \(O(NC)\) computation for \(N\) tokens and \(C\) channels, compared with \(O(N^2C)\) for explicit pairwise attention over all token pairs.

At each stage, the operator receives the key spikes $K_s$ from Eq.~\ref{eq:tm-kv} and the temporally enhanced values $\tilde V_s$ from Eq.~\ref{eq:tm-wkv}, partitioned into $n_h$ heads with $C_h = C/n_h$ channels each.
Each stage scans an \(H\times W\) grid, \(N=HW\): Stage~1 in row-major order, \(n=hW+w\), and Stage~2 in column-major order after transposing the axes. The two aggregations are computed as follows:
\begin{flalign}
  & A_s^{(h)} = \text{Bi-WKV}_{w_h}\big(K_s, \tilde V_s\big), \notag \\
  & A_s^{(v)} = \big[\text{Bi-WKV}_{w_v}\big(K_s^{\top}, \tilde V_s^{\top}\big)\big]^{\!\top}, \notag \\
  & \mathrm{WKV}_{2\mathrm{dir}}\big(K_s, \tilde V_s; w_a\big)
    = A_s^{(a)}, \qquad a \in \{h, v\}, &
  \label{eq:wkv2dir}
\end{flalign}
where Bi-WKV flattens its inputs in row-major order and restores the layout afterward: the transpose \((\cdot)^\top\) exchanges the spatial axes, and the outer transpose returns the vertical-scan output to the original layout. The parameters \(w_h\) and \(w_v\) denote the channel-wise decay coefficients for the two orders. Changing the raster order preserves the recurrent formulation and its \(O(N)\) computation per head and channel. In the static models each of the two stages takes one order, so the two axes are covered across stages. In the event models the single SpikeRWKV stage cannot split its channels between the two orders without leaving too few channels per order, so it runs both and averages them, \(A_s=\tfrac12\big(A_s^{(h)}+A_s^{(v)}\big)\), which keeps each scan at \(O(N)\) per head and channel and adds no parameter, at twice the cost of a single scan in that block. The resulting aggregation \(A_s\) is then passed to \mbox{Selective Spike Gating} below.

\subsubsection{Selective Spike Gating}
\label{sec:gate}


Binarization limits the flexibility of continuous weighting and gating. In Eq.~\ref{eq:biwkv}, binary keys restrict \(e^{k_j}\) to \(1\) or \(e\), giving active keys the same key-dependent weight before distance decay. Similarly, applying a sigmoid directly to binary receptance yields only two gate values. We therefore retain continuous receptance responses before generating a selective binary gate. Inspired by competitive selection~\cite{maass2000wta}, the gate pools channel responses within each head to determine whether to transmit its WKV-aggregated features, without constructing an \(N\times N\) attention matrix.

The locally mixed receptance input \(\hat{X}_r\) from Eq.~\ref{eq:tm-kv} is projected and normalized to produce continuous channel responses. Channel LSE, implemented as log-mean-exp pooling, summarizes the \(C_h\) responses within each head into a single score. This pooling emphasizes stronger responses while remaining differentiable with respect to all channels. A LIF neuron converts the score into a binary gate \(G\), which masks the spatial aggregation \(A_s\). The gated features then pass through an output projection, batch normalization, and another LIF neuron:
\begin{flalign}
  & s_{t,b,i,n} = \log\Big(\frac{1}{C_h}\sum_{j=1}^{C_h}
    \exp\big([\mathrm{BN}(W^{(t)}_R \hat{X}_r)]_{t,b,i,j,n}\big)\Big), \notag \\
  & G_{t,b,i,n} = \mathrm{SN}_{\theta_{\mathrm{abs}}}\big(s_{t,b,i,n}\big), \notag \\
  & O_t = \mathrm{SN}\big(\mathrm{BN}(W_O\,(G \odot A_s))\big), &
  \label{eq:spike-gate}
\end{flalign}
Here, \(t,b,i,j,n\) index the timestep, batch, head, channel within a head, and spatial position, respectively. \(W_R^{(t)}\) is the receptance projection, and \(A_s\) is the spatially aggregated feature map. We set the gate-neuron threshold to \(\theta_{\mathrm{abs}}=0.5\) and the output-neuron threshold to \(1\). The gate produces one binary decision per head and spatial position, broadcast across the head's channels to selectively transmit aggregated features. Beyond the receptance projection, Channel LSE requires \(O(C_h)\) computation per head and token, with no pairwise attention scores. The binary output \(O_t\) is added to the input through a residual connection.

\subsection{Spike Channel-Mixing}
\label{sec:scm}
Spike Channel-Mixing serves as the block's feed-forward module: Q-shift supplies local context, and channel projections refine each token's features. Vision-RWKV expands and contracts the channels with a sigmoid receptance gate; we binarize the intermediate activations and replace the sigmoid with a spiking gate. Given the feature map \(X\) at a timestep, the module computes
{\setlength{\jot}{0pt}%
\setlength{\abovedisplayskip}{6pt plus 2pt minus 2pt}%
\setlength{\belowdisplayskip}{6pt plus 2pt minus 2pt}%
\begin{equation}
  \begin{split}
    \tilde{X}_k &= \lambda_k X + (1-\lambda_k)\,\text{Q-shift}(X), \\
    \tilde{X}_r &= \lambda_r X + (1-\lambda_r)\,\text{Q-shift}(X), \\
    K_c &= \mathrm{SN}\big(\mathrm{SqReLU}(\mathrm{BN}(W^{(c)}_K \tilde{X}_k))\big), \\
    V_c &= \mathrm{SN}\big(\mathrm{BN}(W^{(c)}_V K_c)\big), \\
    R_c &= \mathrm{SN}\big(\mathrm{BN}(W^{(c)}_R \tilde{X}_r)\big), \qquad
    O_c = R_c \odot V_c,
  \end{split}
  \label{eq:cm}
\end{equation}}
where \(\lambda_k\) and \(\lambda_r\) are learnable scalars that balance the original and shifted features. All projections are \(1\times1\) convolutions, and the square ReLU, \(\mathrm{SqReLU}(z)=\max(z,0)^2\), suppresses negative responses and emphasizes stronger positive activations before spike generation.

The key and value projections transform the channel features, while the binary receptance \(R_c\) gates the value spikes \(V_c\). Their product \(O_c\) remains binary and is added to the input through a residual connection. The module requires \(O(C^2)\) computation per token for a fixed expansion ratio and scales linearly with the token count. Its binary intermediate activations also support sparse, event-driven computation on compatible neuromorphic hardware.

\begin{table}[H]
  \centering
  \footnotesize
  \setlength{\tabcolsep}{4pt}
  \renewcommand{\arraystretch}{1.0}
  \setcounter{table}{0}
  \caption{Top-1 accuracy (\%) on CIFAR-10 and CIFAR-100. All entries are \emph{reproduced} under our protocol except Spikformer, whose numbers are \emph{reported}.}
  \label{tab:static}
  \begin{tabular*}{\columnwidth}{@{\extracolsep{\fill}}lcccc}
    \toprule
    \textbf{Method} & \textbf{Param.(M)} & $\boldsymbol{T}$ & \textbf{CIFAR-10} & \textbf{CIFAR-100} \\
    \midrule
    Spikformer~\cite{zhou2023spikformer} & 9.32 & 4 & 95.19 & 78.21 \\
    QKFormer~\cite{zhou2024qkformer}     & 6.74 & 4 & 96.18 & 81.15 \\
    TEFormer~\cite{teformer2026}         & 7.19 & 4 & 96.24 & 80.92 \\
    \midrule
    \textbf{SpikeRWKV (Ours)} & 6.74 & 4 & \textbf{96.37} & \textbf{81.33} \\
    \bottomrule
  \end{tabular*}
\end{table}

\section{Experiments}
\label{sec:exp}

\subsection{Experimental Setup}
\label{sec:setup}

\begin{table*}[!t]
  \centering
  \footnotesize
  \renewcommand{\arraystretch}{1.0}
  \setcounter{table}{1}
  \caption{Top-1 accuracy (\%) on the event-based benchmarks. All entries are \emph{reproduced} under our protocol except Spikformer, which is \emph{reported} on the datasets it covers. The arch.\ column gives the number of stages and the channel width of each model.}
  \label{tab:neuro}
  \begin{tabular*}{\textwidth}{@{\extracolsep{\fill}}lcccccc}
    \toprule
    \textbf{Method} & \textbf{Arch.} & $\boldsymbol{T}$ & \textbf{DVS-Gesture (\%)} & \textbf{CIFAR10-DVS (\%)} & \textbf{N-Caltech101 (\%)} & \textbf{N-CARS (\%)} \\
    \midrule
    Spikformer~\cite{zhou2023spikformer} & 2-384 & 16 & 98.2 & 80.9 & 73.33 & 95.60 \\
    QKFormer~\cite{zhou2024qkformer}     & 2-384 & 16 & 98.6 & 84.1 & 76.09 & 95.29 \\
    TEFormer~\cite{teformer2026}         & 2-384 & 16 & 97.6 & 82.6 & 78.05 & 95.95 \\
    \midrule
    \textbf{SpikeRWKV (Ours)} & 2-384 & 16 & \textbf{98.6} & \textbf{85.1} & \textbf{80.92} & \textbf{96.08} \\
    \bottomrule
  \end{tabular*}
\end{table*}

\begin{table*}[t]
  \centering
  \footnotesize
  \renewcommand{\arraystretch}{1.0}
  \setcounter{table}{2}
  \caption{Results on ImageNet-1K. Baseline entries are \emph{reported} as tabulated in QKFormer~\cite{zhou2024qkformer}; the SpikeRWKV entry is \emph{reproduced}. $^{\dagger}$~Plug-in local receptive-field spiking attention on the same QKFormer backbone, with the fused local-receptive-field attention (LRF-SSA, memory $O(d^2)$) and its neuron-dynamics reduction (LRF-Dyn, memory $O(kd)$)~\cite{zhang2026neuraldynamics}; energy is not reported.}
  \label{tab:imagenet}
  \begin{tabular*}{\textwidth}{@{\extracolsep{\fill}}lllccccc}
    \toprule
    \textbf{Method} & \textbf{Type} & \textbf{Architecture} & \textbf{Input} & \textbf{Param.(M)} & \textbf{Energy (mJ)} & $\boldsymbol{T}$ & \textbf{Top-1 (\%)} \\
    \midrule
    RMP-SNN~\cite{rmp2020} & A2S & VGG-16             & $224^2$ & 39.90 & -- & 2048 & 73.09 \\
    QCFS~\cite{qcfs2022}   & A2S & ResNet-18          & $224^2$ & 11.70 & -- & 1024 & 74.32 \\
    MST~\cite{mst2023}     & A2S & Swin Transformer-T & $224^2$ & 28.50 & -- & 512  & 78.51 \\
    \midrule
    SEW-ResNet~\cite{fang2021sew} & SNN & SEW-ResNet-34 & $224^2$ & 21.79 & 4.89 & 4 & 67.04 \\
    Spikformer~\cite{zhou2023spikformer} & SNN & Spikformer-8-384 & $224^2$ & 16.81 & 7.73 & 4 & 70.24 \\
    Spikingformer~\cite{zhou2023spikingformer} & SNN & Spikingformer-8-384 & $224^2$ & 16.81 & 4.69 & 4 & 72.45 \\
    S-Transformer~\cite{yao2023spikedriven} & SNN & S-Transformer-8-384 & $224^2$ & 16.81 & 3.90 & 4 & 72.28 \\
    \midrule
    ViT~\cite{dosovitskiy2021vit} & ANN & ViT-B/16 & $384^2$ & 86.59 & 254.84 & 1 & 77.90 \\
    DeiT~\cite{touvron2021deit} & ANN & DeiT-B & $224^2$ & 86.59 & 80.50 & 1 & 81.80 \\
    Swin~\cite{liu2021swin} & ANN & Swin Transformer-B & $224^2$ & 87.77 & 70.84 & 1 & 83.50 \\
    \midrule
    QKFormer~\cite{zhou2024qkformer} & SNN & QKFormer-HST-10-384 & $224^2$ & 16.47 & 15.13 & 4 & 78.80 \\
    QKFormer + LRF-SSA$^{\dagger}$ & SNN & QKFormer-HST-10-384 & $224^2$ & 16.55 & -- & 4 & 79.24 \\
    QKFormer + LRF-Dyn$^{\dagger}$ & SNN & QKFormer-HST-10-384 & $224^2$ & 16.44 & -- & 4 & 79.21 \\
    \midrule
    \textbf{SpikeRWKV (Ours)} & SNN & SpikeRWKV & $224^2$ & 16.64 & 20.0 & 4 & \textbf{79.54} \\
    \bottomrule
  \end{tabular*}
\end{table*}

\textbf{Datasets.} We evaluate on static images and event streams. Static image
classification uses CIFAR-10 and CIFAR-100 \cite{krizhevsky2009cifar}
($32\times32$) and ImageNet-1K \cite{deng2009imagenet} ($224\times224$).
Event-based classification uses four neuromorphic datasets: DVS-Gesture
\cite{amir2017dvsgesture}, CIFAR10-DVS \cite{li2017cifar10dvs}, N-Caltech101
\cite{orchard2015ncaltech101} and N-CARS \cite{sironi2018hats}. We encode static
images by direct coding and split event streams into temporal bins, identically
for all methods, with $T$ time steps, $T=4$ for CIFAR-10/CIFAR-100 and $T=16$ for the
neuromorphic datasets.



\textbf{Baselines and protocols.}
We compare SpikeRWKV with Spikformer~\cite{zhou2023spikformer}, QKFormer~\cite{zhou2024qkformer}, and TEFormer~\cite{teformer2026}. For non-ImageNet benchmarks, we retrain QKFormer and TEFormer from scratch in PyTorch using surrogate-gradient learning~\cite{neftci2019surrogate}, retaining their respective input encoding, training epochs, and data augmentation. We follow QKFormer's protocol for the datasets it evaluates and TEFormer's protocol for N-Caltech101 and N-CARS. Spikformer results and all ImageNet-1K baseline results are taken from the original papers; the remaining baseline results are reproduced by us. Given the training cost, we evaluate a single SpikeRWKV configuration with approximately 16.6M parameters on ImageNet-1K. Table~\ref{tab:imagenet} compares it with SNNs at similar parameter budgets and includes ANN-to-SNN conversion methods and full-precision ANNs for context. We train SpikeRWKV on ImageNet-1K using four RTX~6000~Pro GPUs and on all other datasets using a single RTX~5090.

\textbf{Evaluation metrics and energy accounting.} We report Top-1 accuracy and
measure cost by synaptic operations, counting spike-driven ones as accumulate
(AC) and the rest as multiply-accumulate (MAC), with $E_{\mathrm{MAC}}{=}4.6$~pJ
and $E_{\mathrm{AC}}{=}0.9$~pJ for 45~nm CMOS \cite{horowitz2014energy}. We charge
the first layer and every non-spike input as MAC, including the spatial and temporal
key-value paths, while only the inter-block spike-driven path admits AC accounting.
Because QKFormer~\cite{zhou2024qkformer} and TEFormer~\cite{teformer2026} release no
energy code, the conventions may not align exactly, so all figures here, including
ours, are theoretical upper bounds.

\subsection{Static Image Classification}
Table~\ref{tab:static} reports results on CIFAR-10 and CIFAR-100. SpikeRWKV
reaches 96.37\% and 81.33\% Top-1 accuracy, slightly above the strongest spiking
baselines. On CIFAR-10, the three leading methods fall within 0.2 percentage points, while SpikeRWKV exceeds Spikformer by approximately 1.2 points; on CIFAR-100 the margins over
TEFormer~\cite{teformer2026} and
QKFormer~\cite{zhou2024qkformer} are 0.41 and 0.18 points. The two-axis WKV thus
preserves accuracy under recurrent aggregation, while the clearer separation
appears on the event datasets. Static frames carry no temporal structure, so the
Temporal WKV SCAN has little to model here; the margin over Spikformer is carried
by the two-axis Bi-WKV, whose global aggregation is linear in the token count
rather than quadratic.

\setcounter{table}{3}

\subsection{Event-Based Neuromorphic Classification}
Table~\ref{tab:neuro} reports results on DVS-Gesture, CIFAR10-DVS, N-Caltech101
and N-CARS. On DVS-Gesture, a comparatively simple dataset whose classes are
separable by gross motion, strong models saturate and no method pulls ahead; we
tie QKFormer at 98.6\%, whereas the gap widens on the datasets with finer spatial
structure and longer temporal extent. SpikeRWKV
reaches 85.1\% on CIFAR10-DVS and 80.92\% on N-Caltech101, improving over
TEFormer~\cite{teformer2026} by 2.5 and 2.9 points and over
QKFormer~\cite{zhou2024qkformer} by 1.0 and 4.8. On
N-CARS the four methods lie within 0.8 points, so we treat it as near-saturated.
The ordering follows what each dataset stresses: on a simple set the linear
spatial aggregate already suffices, whereas CIFAR10-DVS and N-Caltech101 add fine
spatial layout and longer sequences, which is where two-axis Bi-WKV and the
temporal scan pay off (Sec.~\ref{sec:abl-rate}).

\subsection{ImageNet-1K}
Table~\ref{tab:imagenet} reports ImageNet-1K results. Conversion baselines need
512--2048 time steps to reach their ANN counterparts; the spiking transformers
run at $T{=}4$. Within its $\sim$16.6M-parameter budget, SpikeRWKV reaches 79.54\%
Top-1, 0.74 points above QKFormer-HST-10-384, and it exceeds the full-precision
ViT-B/16 at $384^2$ in accuracy, at 20.0~mJ against 254.84~mJ; the 15.13~mJ \emph{reported} for
QKFormer-HST-10-384 is lower because we charge the spatial and temporal
key-value paths as MAC, while the ANN transformers consume 3.5 to 12.7 times our
energy (Figure~\ref{fig:imagenet_pareto}). The gain over QKFormer-HST-10-384
comes from replacing its channel-gated attention with the recurrent aggregation,
which keeps the cost linear at $384^2$ input while the gate keeps the transmitted
responses binary.

\section{Ablation Studies}
\label{sec:ablation}
We ablate the SpikeRWKV block on CIFAR-10, CIFAR-100 and \mbox{CIFAR10-DVS},
keeping the backbone and training recipe fixed. All variants retain the spiking
patch embedding and the Q-shift of the spiking Vision-RWKV block, isolating the contributions of two-axis Bi-WKV, Selective Spike Gating, and the Temporal WKV SCAN. We first evaluate these components in combination, then examine the design choices within each component separately.

\subsection{Component Build-up}
\label{sec:abl-rate}
Table~\ref{tab:abl-rate} builds the block up on CIFAR10-DVS, from a
single-direction scan at 81.9\% to the full model at 85.1\%. Every row keeps the
patch embedding and the Q-shift, and the first row has no head-level spike gate
and no temporal state. Two-axis Bi-WKV adds 1.0 point, Selective Spike Gating
1.5 and the Temporal WKV SCAN 0.7, 3.2 points together; the per-channel-mask
variant examined in Sec.~\ref{sec:gateabl} sits at 83.4\%, so the 82.9\% row has no gate
at all.

The spatial step is the only one that raises activity, from 0.1357 to 0.1489,
because a second scan revisits every position; it buys 1.0 point, and the gate
then adds 1.5 points while lowering the rate to 0.1341, so the later gains are
not bought with denser spikes. The gate contributes most because binarization
discards the magnitude of the aggregated response, and a head-level score
restores a coarse, spike-compatible confidence. The
scan adds 0.7 points at the lowest rate, 0.1245, so its gain is temporal evidence
rather than activity.

\begin{table}[!ht]
  \centering
  \footnotesize
  \setlength{\tabcolsep}{2pt}
  \renewcommand{\arraystretch}{0.98}
  \caption{Cumulative component ablation on CIFAR10-DVS: accuracy, firing rate, and estimated energy consumption.}
  \label{tab:abl-rate}
  \begin{tabular}{@{}lccc@{}}
    \toprule
    Model & CIFAR10-DVS (\%) & Firing rate & Energy (mJ) \\
    \midrule
    single-direction scan & 81.9 & 0.1357 & 2.5133 \\
    + Bi-WKV & 82.9 & 0.1489 & 2.6594 \\
    + Selective Spike Gating & 84.4 & 0.1341 & 3.2717 \\
    + Temporal WKV SCAN & \textbf{85.1} & 0.1245 & 3.3131 \\
    \bottomrule
  \end{tabular}
\end{table}

\subsection{Bi-WKV Aggregation}
The first row of Table~\ref{tab:abl-spatial} runs a single scan direction, i.e.
the one-dimensional recurrence of Vision-RWKV, so the comparison isolates our
spatial contribution rather than Q-shift. A single direction
costs 0.26 and 0.31 points on CIFAR-10 and CIFAR-100, and the loss is larger on
CIFAR-100, where classes differ by the vertical arrangement of parts; running
both axes recovers the gap to 96.37\% and 81.33\%. All CIFAR-10 variants lie
within 0.28 points, so we read the CIFAR-100 trend as informative. In the default
order Stage~1 scans horizontally and Stage~2 vertically; swapping the two costs
0.05 and 0.28 points at the same energy, so the assignment matters more than the
number of directions. The second axis costs 1.32~mJ, and four scan directions add
0.02 points for 0.34\% more energy, so we keep two axes.

\vspace{4pt}
\noindent\begin{minipage}{\columnwidth}
  \centering
  \footnotesize
  \setlength{\tabcolsep}{2pt}
  \renewcommand{\arraystretch}{0.98}
  \captionof{table}{Scan direction ablation on CIFAR-10/CIFAR-100 at $T{=}4$. Energy is
  measured on the shared $32\times32$ input and backbone.}
  \label{tab:abl-spatial}
  \begin{tabular}{@{}lccc@{}}
    \toprule
    Scan direction & CIFAR-10 (\%) & CIFAR-100 (\%) & Energy (mJ) \\
    \midrule
    single-direction scan & 96.11 & 81.02 & 6.8033 \\
    two-axis-rev & 96.32 & 81.05 & 8.1192 \\
    two-axis & 96.37 & 81.33 & 8.1192 \\
    four-dir.\ scans & \textbf{96.39} & \textbf{81.35} & 8.1466 \\
    \bottomrule
  \end{tabular}
\end{minipage}

\subsection{Selective Spike Gating}
\label{sec:gateabl}
\begin{figure}[H]
  \centering
  \includegraphics[width=0.82\columnwidth]{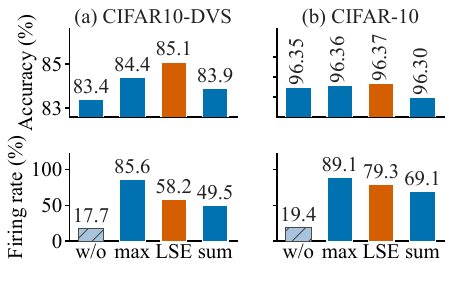}
  \caption{Top-1 accuracy (top) and gate firing rate (bottom) of the four
  gate-pooling variants on (a)~CIFAR10-DVS and (b)~CIFAR-10. LSE pooling gives
  the best accuracy at a firing rate below that of max pooling on both datasets.}
  \label{fig:abl-gate}
\end{figure}

The gate pools channel responses within a head, and the pooling rule matters most
on event streams, where per-head statistics vary more across timesteps
(Figure~\ref{fig:abl-gate}). Max pooling keeps only the strongest channel and
fires on 85.6\% of positions, summation dilutes the pooled score and fires on
49.5\%, while log-mean-exp (LSE) averages smoothly and lands between them at
58.2\%; on CIFAR10-DVS this gives 85.1\% against 84.4\% for max pooling and
83.9\% for summation, all above the 83.4\% of the no-competition variant.
CIFAR-10 shows the same ordering, with accuracies within 0.07 points and rates of
79.3\%, 69.1\% and 89.1\%; we adopt LSE, since accuracy at a moderate rate
matters more here than sparsity alone.

\subsection{Temporal WKV SCAN}
\begin{figure}[H]
  \centering
  \includegraphics[width=0.84\columnwidth]{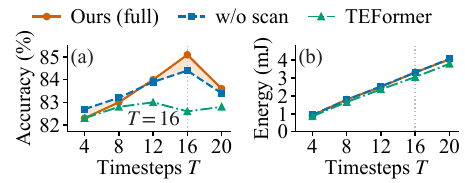}
  \caption{Timestep sensitivity on CIFAR10-DVS: (a)~accuracy of the full model,
  the scan-free backbone and the reproduced TEFormer baseline; (b)~energy (mJ).}
  \label{fig:timestep}
\end{figure}

Figure~\ref{fig:timestep} isolates the recurrent Temporal WKV SCAN on CIFAR10-DVS by
sweeping the timestep budget $T$. With the scan, accuracy climbs from 82.3\% at
$T{=}4$ to 85.1\% at $T{=}16$ before slipping to 83.6\% at $T{=}20$, so we fix
$T{=}16$ as the default. TEFormer stays within 82.3--83.0\% and peaks at 83.0\%
($T{=}12$); the scan is level with it at $T{=}4$ and leads by 2.5 at $T{=}16$.
Relative to the scan-free backbone it trails by 0.4 points at $T{=}4$ and leads
by 0.7 at $T{=}16$, and its lead grows with $T$ up to the operating point, which
identifies the gain as temporal rather than parametric: the recurrence keeps
accumulating evidence as more timesteps arrive, while the scan-free backbone
saturates. Panel~(b) shows that energy grows roughly
linearly with $T$; TEFormer uses less, 3.05~mJ against 3.31~mJ at $T{=}16$, so,
as on ImageNet-1K, the accuracy gain carries an energy cost.

\section{Limitations}
\label{sec:limitations}

Inter-block communication and spike-gated computation stay spike-driven, but the
leaky Temporal WKV SCAN carries a graded temporal state along the value pathway;
we charge that mixing as MAC, and a fully binary state is the next step. Energy
figures are analytic, omit memory traffic and idle power, and follow the
baselines' own accounting in Table~\ref{tab:imagenet}. On ImageNet-1K we compare
one $\sim$16.6M-parameter point against published numbers, so the ablations carry
more weight than the ranking.

\section{Conclusion}
SpikeRWKV brings recurrent linear aggregation into a spiking vision backbone: a
two-axis Bi-WKV aggregates spatial context at a linear cost, and the Temporal WKV
SCAN carries state across timesteps without pairwise interaction. Q-shift supplies
local detail, and a feature-selective gate weights the aggregated features while
regulating activity at negligible cost. It is most accurate on CIFAR10-DVS and
N-Caltech101, matches or exceeds the spiking transformer baselines elsewhere, and
leads at its $\sim$16.6M-parameter ImageNet-1K budget at lower energy than
full-precision ANN transformers. Ablations attribute the gains
to the scan direction, the selective gate, and the Temporal WKV SCAN; future work
will move the internal state toward binary form and measure it on neuromorphic
hardware.

\section*{Reproducibility Statement}
All datasets are publicly available: CIFAR-10/100
\cite{krizhevsky2009cifar}, ImageNet-1K \cite{deng2009imagenet}, DVS-Gesture
\cite{amir2017dvsgesture}, CIFAR10-DVS \cite{li2017cifar10dvs}, N-Caltech101
\cite{orchard2015ncaltech101} and N-CARS \cite{sironi2018hats}. We train
SpikeRWKV and the retrained baselines from scratch with the surrogate-gradient
method \cite{neftci2019surrogate}, following the QKFormer \cite{zhou2024qkformer}
and TEFormer \cite{teformer2026} recipes of Sec.~\ref{sec:setup}; Spikformer and
the ImageNet-1K entries are quoted as reported. Energy is estimated analytically
with $E_{\mathrm{MAC}}{=}4.6$~pJ and $E_{\mathrm{AC}}{=}0.9$~pJ for 45~nm CMOS
\cite{horowitz2014energy}. Code and configuration files will be released upon
publication.

\section*{LLM Usage Statement}
Large language models were used only as auxiliary tools and did not contribute to
the scientific claims. Figures~\ref{fig:overview} and~\ref{fig:framework} were
drawn in illustration software; the rest were produced by plotting scripts
written with LLM assistance from the result tables, and the authors verified
every plotted value. DeepSeek in the Trae IDE drafted and edited the text and
wrote the plotting scripts; DeepSeek in OpenCode wrote and debugged the training
scripts; Codex with GPT gave review-style feedback on the manuscript. The authors
approved all output and take full responsibility for the content.

{
\small
\bibliographystyle{ieeenat_fullname}
\bibliography{references}
}

\end{document}